\documentclass[10pt,twocolumn]{article}

\usepackage[margin=0.75in]{geometry}
\usepackage{amsmath,amssymb,amsfonts}
\usepackage{graphicx}
\usepackage{booktabs}
\usepackage{cite}
\usepackage{hyperref}
\usepackage{caption}
\usepackage{textcomp}
\usepackage{algorithm}
\usepackage{algpseudocode}
\usepackage{multirow}
\usepackage{placeins}

\title{Kinematic Evaluation of Primate-Derived Finger Length Proportions in Robotic Hands}

\author{
    Hyojae Kang$^{1}$, Giup Seo$^{1}$, GilHwan Kim$^{1}$, Yeong Jae Park$^{1}$, Jae-Young Lee$^{1}$, \\
     Jeongdo Ahn$^{1}$, and Dong Il Park$^{1,2,*}$\\
    $^{1}$Advanced Robotics Research Center, Korea Institute of Machinery \& Materials (KIMM) \\
    Daejeon 34103, Republic of Korea \\
    $^{2}$Department of Mechanical Engineering, University of Science \& Technology (UST) \\
    Daejeon 34113, Republic of Korea \\
    $^{*}$Corresponding author: \texttt{parkstar@kimm.re.kr}
}

\begin{document}
\date{}
\maketitle

\thispagestyle{plain}
\begingroup
\renewcommand{\thefootnote}{}
\footnotetext{This manuscript has been submitted for possible publication.}
\endgroup

\begin{abstract}
This study investigates the effects of primate-derived thumb and index finger length proportions on fingertip reachability and two-finger manipulation in robotic hands. Forty-two kinematic models, including three original robot models, were generated using length proportions from 13 primate species while retaining joint arrangements and limits. Fingertip workspaces were evaluated using voxel-based analysis, and manipulation capabilities using KaRMA at ten normalized object radii. Feasible initial grasps were detected only at radii of 0.05--0.35. All primate-derived models exhibited smaller common workspace volumes than their original models, with Platyrrhini-derived models ranking highest among the derived models. For all three original models, translational scores peaked at 0.15 and rotational scores at 0.05. Across radii of 0.05--0.25, Pearson correlations between common workspace volume and translational scores remained high (0.808--0.992), whereas those with rotational scores decreased for all templates. At 0.05, Spearman correlations with rotational scores exceeded those with translational scores only for Shadow.
\end{abstract}


\section{Introduction}\label{sec:introduction}

The human hand performs a wide range of grasping and manipulation tasks. These capabilities depend on several factors, including finger length proportions, joint ranges of motion, musculoskeletal structure, and sensorimotor control~\cite{ref1,ref2,ref5}. Precision grasping, object manipulation, and tool use are also observed in non-human anthropoids~\cite{ref2,ref5}. However, hand morphology and grasping movements vary across species~\cite{ref1,ref2,ref3,ref4}. Such morphological diversity suggests that the hands of non-human anthropoids, as well as the human hand, may serve as references for robotic hand design.

Various robotic hands have been developed to reproduce the grasping and manipulation capabilities of the human hand~\cite{ref6,ref7}. Recent examples of robotic hands with multiple degrees of freedom (DoFs) include the ORCA Hand~\cite{ref8} and LEAP Hand~\cite{ref9}, while the Shadow Hand~\cite{ref10} and Allegro Hand~\cite{ref11} have been used in studies on in-hand manipulation. Other designs have incorporated linkage-driven mechanisms~\cite{ref12}, hybrid rigid-soft fingers~\cite{ref13}, human-like kinematic structures and passive mechanical properties~\cite{ref14}, and high-resolution tactile sensing~\cite{ref15}.

Previous studies have investigated the relationships between robotic hand design variables and performance metrics~\cite{ref16}. Borràs and Dollar~\cite{ref6} performed dimensional synthesis to maximize the precision manipulation workspace, while Hota and Kumar~\cite{ref17} investigated the effects of finger base locations, link lengths, and object size on the manipulation workspace. Other studies have addressed kinematic optimization based on finger workspace intersections and maximum graspable object size~\cite{ref18}, dimensional synthesis of metamorphic palm structures for workspace maximization~\cite{ref19}, performance evaluation of different thumb DoF configurations~\cite{ref20}, and optimization of finger length proportions~\cite{ref32}.

Among anthropoids, the relative lengths of the thumb and other fingers, as well as their segment length proportions, vary across species~\cite{ref2,ref5,ref4}. Feix et al.~\cite{ref4} used kinematic models of the thumb and index finger of extant and fossil primates to evaluate precision grip and manipulation potential with respect to hand proportions, joint ranges of motion, and object size. Liu et al.~\cite{ref21} evaluated the manipulative potential of anthropoids using a global manipulation index (GMI) that accounts for the common reachable workspace and dexterity within that workspace. Hu et al.~\cite{ref22} reconstructed possible hand proportions from anthropoid morphological data and investigated whether hand proportions with greater manipulative potential than those of the human hand could exist. Bardo et al.~\cite{ref5} used musculoskeletal simulations to investigate the effects of hand proportions on tool grip abilities and the muscle forces required for different grip types. These studies provide quantitative insights into the relationship between hand proportions and manipulative potential in anthropoids. However, whether the same anthropoid length proportions lead to similar changes in kinematic performance when applied to robotic hands with different joint architectures remains unclear.

Robotic hand dexterity can be classified into potential dexterity, grasp dexterity, and manipulation dexterity according to the state of interaction between the hand and an object~\cite{ref23}. Fingertip workspace and manipulability, when evaluated without considering object contact, are measures of potential dexterity. These metrics alone, however, do not directly quantify grasping or manipulation capabilities~\cite{ref23,ref24}. Although evaluation methods based on physical grasping and manipulation tasks have been proposed~\cite{ref25,ref26,ref27}, the performance of such tasks depends not only on the kinematic structure but also on actuators, contact and friction conditions, sensors, and control methods~\cite{ref23,ref29}. In learning-based manipulation, the control policy and learning method are additional factors~\cite{ref10,ref11,ref31}. A method that evaluates manipulation capability while limiting the influence of non-kinematic factors is therefore useful for comparing performance across different length proportions.

Peticco and Agrawal~\cite{ref24} proposed the KaRMA metric to evaluate the translational and rotational manipulation capabilities of a spherical object using kinematic models of robotic hands. KaRMA evaluates object manipulation while maintaining rolling contact between the object and the thumb and index finger, without requiring a separate manipulation policy or training data. Their study also reported a correlation between the overlap workspace of the thumb and index finger and translational manipulation capability. The overlap workspace provides a measure of geometric opposition potential, whereas KaRMA evaluates kinematic manipulation capability under object contact constraints. While their study compared the manipulation capabilities of different robotic hands, the present study focuses on performance variations resulting from changes in length proportions within each robotic hand architecture.

In this study, we investigate the effects of anthropoid length proportions on the kinematic performance of robotic hands with different joint architectures. Forty-two kinematic models are generated using the Shadow, Allegro, and LEAP hands and morphological data from 13 anthropoid species. Individual and common fingertip workspaces are evaluated using voxel-based reachability analysis, and translational and rotational manipulation capabilities are assessed using KaRMA across different object sizes. These comparisons examine whether the effects of length proportions vary across robotic architectures and object sizes, and how the association between common workspace volume and manipulation scores changes with object size.

The remainder of this paper is organized as follows. Section~\ref{sec:methodology} describes the generation of robotic kinematic models based on anthropoid length proportions and the evaluation methods. Section~\ref{sec:analysis} defines the metrics used for comparative kinematic analysis. Section~\ref{sec:results} presents the evaluation results. Section~\ref{sec:discussion} discusses the relationship between length proportions, geometric opposition potential, and kinematic manipulation capability, along with the implications and limitations of the study. Finally, Section~\ref{sec:conclusion} concludes the paper.

\section{Methodology}\label{sec:methodology}

\subsection{Primate-derived length parameters}\label{subsec:morphology}

This study evaluates the effect of thumb and index finger length proportions on fingertip workspace overlap and two-finger object manipulation. The Shadow, Allegro, and LEAP hands are used as three distinct robotic kinematic templates. For each template, its original length parameters and 13 primate-derived length vectors are evaluated, yielding 42 models. The joint arrangement and joint limits of each template are retained while seven selected geometric lengths are varied. The models therefore represent robotic hands with primate-derived length proportions, rather than anatomical reconstructions of primate hands.

The input morphology dataset consists of species-level length proportions associated with the thumb and index metacarpals and phalanges, based on the morphology data reported by Feix et al.~\cite{ref4}. The dataset contains three species of Platyrrhini, four species of Cercopithecidae, and six species of Hominoidea. Table~\ref{tab:morphology} lists the species-level length proportions before final normalization. Each species is represented by one length vector; specimen-level variability is not evaluated. The reported specimen counts are not used as weights in the robotic model comparisons.

\begin{figure}[!t]
\centering
\includegraphics[width=.70\columnwidth]{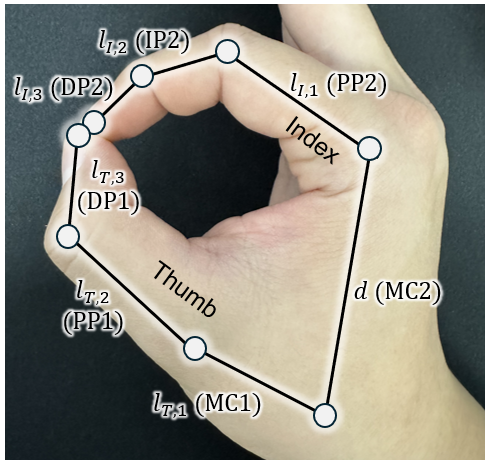}
\caption{Mapping of primate morphological length parameters to the seven geometric design parameters of the robotic thumb-index model.}
\label{fig:morphology}
\end{figure}

Fig.~\ref{fig:morphology} illustrates the seven adjustable length parameters of the thumb-index kinematic model, consisting of the distance between the two finger bases and three segment lengths for each finger. Let \(r\) denote the robotic template and \(s\) the species. The seven adjustable length parameters are expressed as

\begin{equation}
\mathbf{l}_{r,s} =
\begin{bmatrix}
 d & l_{T,1} & l_{T,2} & l_{T,3} &
 l_{I,1} & l_{I,2} & l_{I,3}
\end{bmatrix}^{\mathsf T},
\label{eq:length_vector}
\end{equation}

where \(d\) is the distance between the first thumb and index joint origins, and the three lengths of each finger describe selected inter-joint segments and the terminal segment. Subscripts \(T\) and \(I\) denote the thumb and index finger, respectively. The input species vector is arranged as

\begin{equation}
\mathbf{a}_{s}=[\mathrm{MC2},\mathrm{MC1},\mathrm{PP1},\mathrm{DP1},
\mathrm{PP2},\mathrm{IP2},\mathrm{DP2}]^{\mathsf T}.
\label{eq:species_vector}
\end{equation}

The correspondence between MC2 and \(d\) is a modeling assumption used to include the relative placement of the two robotic fingers in the comparison. MC2 is an anatomical metacarpal length, whereas \(d\) is a distance between robotic joint origins; these quantities are not anatomically equivalent.

The sum of the seven selected lengths of the original model is defined as

\begin{equation}
L_{r,0}=\mathbf{1}^{\mathsf T}\mathbf{l}_{r,0},
\label{eq:length_sum}
\end{equation}

where the subscript \(0\) denotes the original geometry.

The species vector is renormalized to remove rounding error, and the robotic lengths are assigned as

\begin{equation}
\mathbf{u}_s=\frac{\mathbf{a}_s}{\mathbf{1}^{\mathsf T}\mathbf{a}_s},
\qquad
\mathbf{l}_{r,s}=L_{r,0}\mathbf{u}_s.
\label{eq:normalization}
\end{equation}

\begin{table*}[!t]
\centering
\caption{Species-level length proportions derived from Feix et al.~\cite{ref4} before final unit-sum normalization. Here, \(n\) denotes the number of specimens.}
\label{tab:morphology}
\small
\begin{tabular}{llrrrrrrrr}
\toprule
Group & Species & $n$ & MC2 & MC1 & PP1 & DP1 & PP2 & IP2 & DP2 \\
\midrule
\multirow{3}{*}{Platyrrhini}
& \textit{Alouatta seniculus} & 6 & 0.2042 & 0.1476 & 0.1451 & 0.0899 & 0.2064 & 0.1306 & 0.0762 \\
& \textit{Cebus albifrons} & 9 & 0.2206 & 0.1574 & 0.1371 & 0.0947 & 0.1814 & 0.1202 & 0.0886 \\
& \textit{Sapajus apella} & 6 & 0.2394 & 0.1635 & 0.1313 & 0.0824 & 0.1888 & 0.1185 & 0.0762 \\
\midrule
\multirow{4}{*}{Cercopithecidae}
& \textit{Macaca fascicularis} & 17 & 0.2902 & 0.1810 & 0.1118 & 0.0553 & 0.1851 & 0.1111 & 0.0652 \\
& \textit{Macaca mulatta} & 7 & 0.2877 & 0.1819 & 0.1083 & 0.0548 & 0.1852 & 0.1119 & 0.0701 \\
& \textit{Papio hamadryas} & 7 & 0.3093 & 0.2005 & 0.1067 & 0.0614 & 0.1593 & 0.0947 & 0.0680 \\
& \textit{Presbytis cristata} & 9 & 0.3106 & 0.1559 & 0.0847 & 0.0452 & 0.2138 & 0.1289 & 0.0609 \\
\midrule
\multirow{6}{*}{Hominoidea}
& \textit{Gorilla gorilla} & 4 & 0.3105 & 0.1606 & 0.1028 & 0.0677 & 0.1815 & 0.1152 & 0.0616 \\
& \textit{Homo sapiens} & 45 & 0.2673 & 0.1797 & 0.1267 & 0.0914 & 0.1656 & 0.0979 & 0.0714 \\
& \textit{Pan paniscus} & 5 & 0.3267 & 0.1514 & 0.0987 & 0.0654 & 0.1787 & 0.1159 & 0.0637 \\
& \textit{Pan troglodytes} & 7 & 0.3229 & 0.1428 & 0.0960 & 0.0708 & 0.1878 & 0.1181 & 0.0616 \\
& \textit{Pongo pygmaeus} & 10 & 0.3259 & 0.1484 & 0.0854 & 0.0406 & 0.2179 & 0.1217 & 0.0608 \\
& \textit{Hylobates lar} & 5 & 0.2963 & 0.1654 & 0.0958 & 0.0471 & 0.2021 & 0.1345 & 0.0587 \\
\bottomrule
\end{tabular}
\end{table*}

\begin{figure}[!t]
\centering
\includegraphics[width=.86\columnwidth]{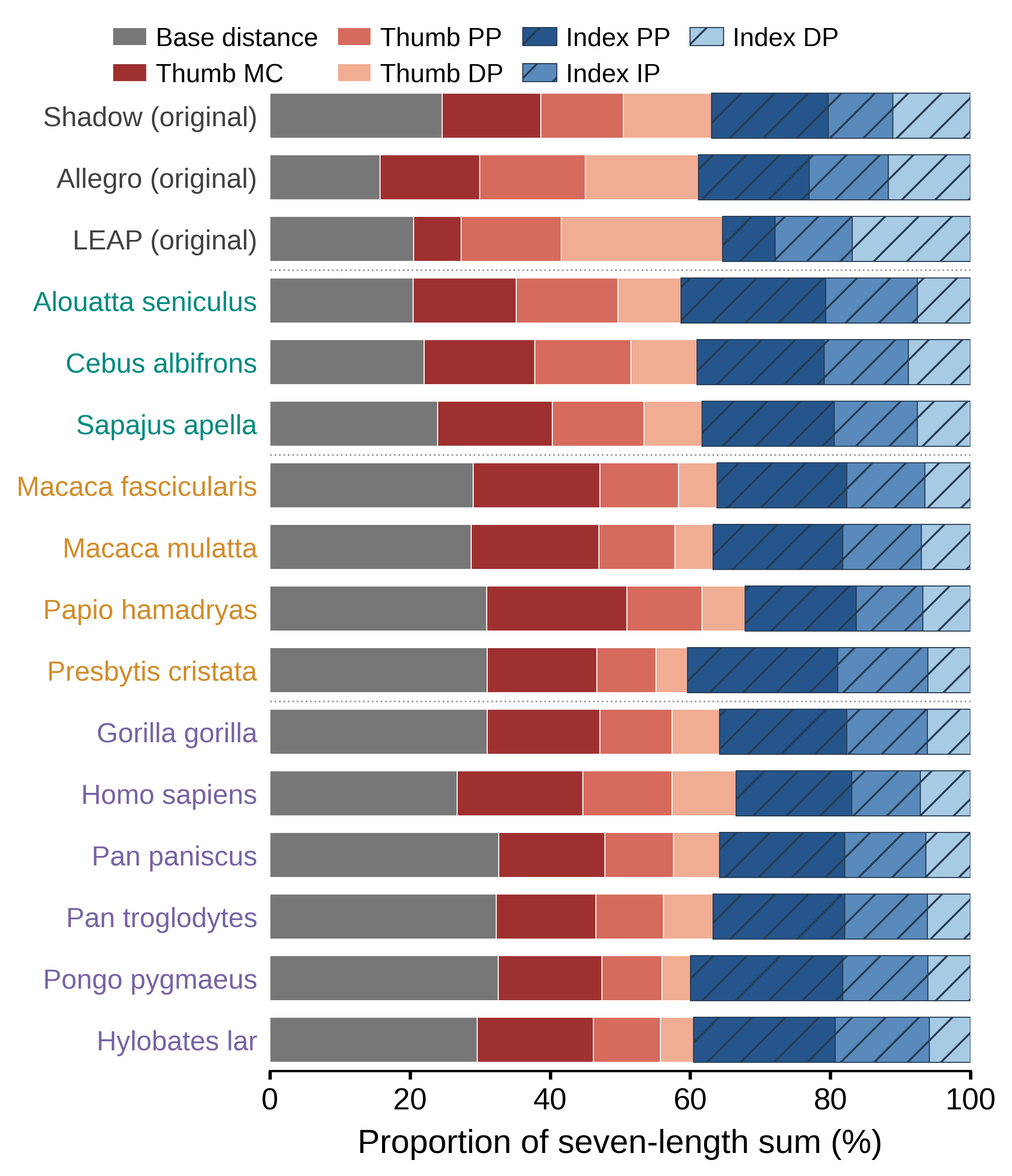}
\caption{Normalized length proportions of the original robotic templates and 13 primate species. Solid red bars and diagonally hatched blue bars represent the thumb and index finger segments, respectively.}
\label{fig:lengths}
\end{figure}

Consequently, \(\mathbf{1}^{T}\mathbf{l}_{r,s} = L_{r,0}\) for each species within a template. Other mechanical offsets are excluded from this sum and retained at their original values. Fig.~\ref{fig:lengths} compares the assigned proportions with those of the original robotic models.

\subsection{Generation of robotic kinematic models}\label{subsec:models}

For a selected inter-joint translation vector \(\mathbf{t}_{j,0}\) in the original unified robot description format (URDF), its direction is retained and its magnitude is replaced by the assigned length \(l_{j,r,s}\):

\begin{equation}
\mathbf{t}_{j,r,s}=l_{j,r,s}
\frac{\mathbf{t}_{j,0}}{\|\mathbf{t}_{j,0}\|_2}.
\label{eq:segment_scaling}
\end{equation}

\begin{figure}[!t]
\centering
\includegraphics[width=.91\columnwidth]{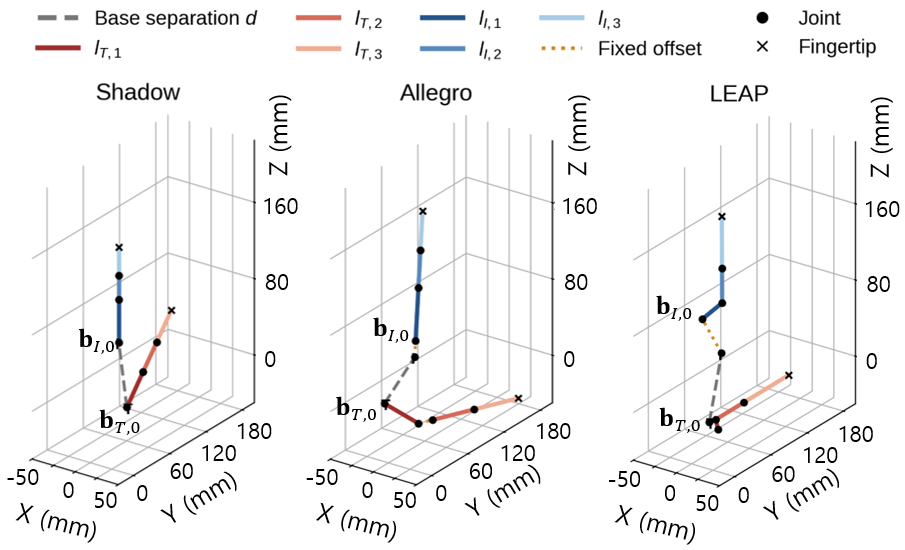}
\caption{Geometric length parameters of the Shadow, Allegro, and LEAP kinematic models at their clipped neutral postures. The \(Z\) coordinate is referenced to the thumb base, and all panels share the same physical scale.}
\label{fig:kinematic_models}
\end{figure}

The neutral skeletons and length assignment for the three robotic templates are shown in Fig.~\ref{fig:kinematic_models}. The thumb base origin \(\mathbf{b}_{T,0}\) is fixed. The index base origin is translated along the original vector connecting the two origins, expressed in their common parent frame:

\begin{equation}
\mathbf{b}_{I,r,s}=\mathbf{b}_{T,0}+d_{r,s}
\frac{\mathbf{b}_{I,0}-\mathbf{b}_{T,0}}
{\|\mathbf{b}_{I,0}-\mathbf{b}_{T,0}\|_2}.
\label{eq:base_scaling}
\end{equation}

The terminal lengths \(l_{T,3}\) and \(l_{I,3}\) are assigned through the corresponding \texttt{tip\_length\_m} entries in the robot configuration. Fixed terminal frame translations are scaled with their associated terminal length where applicable. The joint axes, rotational components of the fixed joint transformations, and joint position limits are unchanged. Kinematic joint coupling was eliminated from all 42 models, including the three original models, allowing each selected thumb and index revolute joint to move independently within its original joint limits. The absence of mimic constraints and the correspondence between selected joints and configuration DoFs were verified after loading each model. Thus, the models represent uncoupled kinematic structures rather than the complete mechanical and actuation characteristics of the physical hands.

For fingertip position evaluation, the forward kinematics of finger \(f \in \left\{ T,\ \ I \right\}\) are written as

\begin{equation}
{}^{0}\mathbf{T}_{f}(\mathbf{q}_f;\mathbf{l}_{r,s})=
\prod_{j=1}^{n_f}\left(\mathbf{A}_{f,j}(\mathbf{l}_{r,s})
\mathbf{R}_{f,j}(q_{f,j})\right),
\label{eq:fk}
\end{equation}

where \(\mathbf{A}_{f,j}\) denotes the fixed transform before joint motion, including the relevant base transformation in the first factor, and \(\mathbf{R}_{f,j}\) is the homogeneous revolute joint transformation about the original joint axis.

The fingertip position \(\mathbf{p}_{f}\) is obtained by transforming the physical terminal point in the last-link frame, not the center of the terminal capsule hemisphere. In the capsule representation, let \(\mathbf{v}_{f}\) denote the terminal centerline vector and \(r_{c}\) the capsule radius defined in Section~\ref{subsec:karma}. The local physical tip vector is expressed as

\begin{equation}
\mathbf{p}_{f,\mathrm{tip}}^{\mathrm{local}}=
\mathbf{v}_{f}+r_c\frac{\mathbf{v}_{f}}{\|\mathbf{v}_{f}\|_2}.
\label{eq:tip}
\end{equation}

The terminal centerline length is \(l_{f,3} - r_{c}\) in these models. The tip direction is determined by the terminal geometry information and fallback rules of the reference implementation. All assigned terminal lengths are required to exceed \(r_{c}\).

\subsection{Voxel-based fingertip reachability}\label{subsec:reachability}

The admissible joint space of finger \(f\) is defined as

\begin{equation}
\mathcal{Q}_{f}=\prod_{j=1}^{n_f}[q_{f,j}^{\min},q_{f,j}^{\max}].
\label{eq:joint_space}
\end{equation}

The corresponding theoretical fingertip workspace is

\begin{equation}
\mathcal{W}_f=\{\mathbf{p}_f(\mathbf{q}_f):\mathbf{q}_f\in\mathcal{Q}_f\}.
\label{eq:workspace}
\end{equation}

Only fingertip position and joint limits are considered here. The other joints remain at their clipped neutral positions during the individual finger calculations. Thus, intersection of the two individual workspaces is used as a geometric proxy for opposition potential, not as a set of feasible simultaneous grasps.

The workspace is discretized using a Cartesian grid with voxel edge length \(\Delta = 5\,\mathrm{mm}\). For an integer index \(\mathbf{k} \in \mathbb{Z}^{3}\), the corresponding half-open voxel is

\begin{equation}
B_{\mathbf{k}}=\prod_{a=1}^{3}[k_a\Delta,(k_a+1)\Delta).
\label{eq:voxel}
\end{equation}

A voxel is theoretically reachable if there exists at least one \(\mathbf{q}_{f} \in \mathcal{Q}_{f}\) such that \(\mathbf{p}_{f}\left( \mathbf{q}_{f} \right) \in B_{\mathbf{k}}\). Reachability is not restricted to the voxel center.

A conservative reach bound \(R_{f}\) is formed by summing the norms of the inter-joint translations in the active serial chain and the distance from the last joint origin to the physical fingertip. A small numerical margin of \(10^{- 9}\,\mathrm{m}\) is added. By the triangle inequality, all fingertip positions are contained within the sphere of radius \(R_{f}\) centered at the first joint origin. Candidate voxels are enumerated by retaining every voxel whose closed bounding box intersects that sphere:

\begin{equation}
\mathcal{C}_f=\left\{\mathbf{k}:\operatorname{dist}(\mathbf{b}_f,
\overline{B}_{\mathbf{k}})\leq R_f\right\}.
\label{eq:candidates}
\end{equation}

The distance is evaluated using the closest point on the box. For the initial common-workspace scan, only the candidates in \(\mathcal{C}_{T} \cap \mathcal{C}_{I}\) need to be examined. For individual workspace evaluation, each complete candidate set \(\mathcal{C}_{f}\) is examined separately.

Each candidate voxel is checked using bounded nonlinear least squares. An inset box \(B_{\mathbf{k}}^{\epsilon}\) is formed by shifting the lower and upper boundaries inward by \(\epsilon = \min(0.1\tau,0.02\Delta)\), where \(\tau = 1\,\mathrm{mm}\). With \(\Pi_{B}\) denoting componentwise projection onto a closed box, the numerical problem for a voxel is

\begin{equation}
\min_{\mathbf{q}_f\in\mathcal{Q}_f}
\frac{1}{2}\left\|
\frac{\mathbf{p}_f(\mathbf{q}_f)-
\Pi_{B_{\mathbf{k}}^{\epsilon}}(\mathbf{p}_f(\mathbf{q}_f))}{\Delta}
\right\|_2^2 .
\label{eq:ik}
\end{equation}

An analytical position Jacobian is supplied to the least-squares solver. For a revolute joint, the corresponding column of the fingertip Jacobian is \(\mathbf{a}_{j}^{0} \times \left( \mathbf{p}_{f} - \mathbf{o}_{j}^{0} \right)\), where \(\mathbf{a}_{j}^{0}\) and \(\mathbf{o}_{j}^{0}\) are the current joint axis and origin in the common coordinate frame. The residual Jacobian is obtained by retaining the rows corresponding to components outside the inset box and dividing by \(\Delta\).

A pool of \(2^{12} = 4096\) scrambled Sobol joint configurations is generated separately for each finger, using seeds 42 and 43 for the thumb and index finger. The clipped neutral posture and the midpoint of the joint limits are added to the pool. The four configurations whose fingertip positions are nearest to the candidate voxel center are used as initial guesses. A feasible initial guess is accepted directly; otherwise each guess is refined with bounded least squares, with at most 45 function evaluations. The returned configuration is independently checked by forward kinematics. Acceptance requires both

\begin{equation}
\begin{aligned}
\mathbf{p}_f(\mathbf{q}_f)&\in B_{\mathbf{k}},\\
\left\|\mathbf{p}_f-\Pi_{B_{\mathbf{k}}^{\epsilon}}(\mathbf{p}_f)\right\|_2&\leq\tau.
\end{aligned}
\label{eq:acceptance}
\end{equation}

Accordingly, the Sobol sequence initializes the numerical search; workspace volume is not estimated by counting Sobol samples. Every candidate voxel is checked independently, and each accepted voxel contributes exactly once. A failed bounded search is treated as an undetected voxel, not as proof of mathematical non-reachability.

\subsection{Two-finger manipulation evaluation using KaRMA}\label{subsec:karma}

The KaRMA metric proposed by Peticco and Agrawal~\cite{ref24} was employed to evaluate two-finger manipulation capability under object contact constraints. KaRMA evaluates the translational and rotational manipulation capabilities of a spherical object under two-finger rolling contact. Starting from an initial grasp configuration, reachable object positions and orientations are explored using breadth-first search (BFS) and rolling-contact quadratic programming (QP), subject to joint limits, collision constraints, and antipodal grasp feasibility.

The translational metric (KaRMA-T) is computed for each initial grasp as

\begin{equation}
    K_T = \frac{N_v \Delta_K^3}{L_{\mathrm{ref},r,0}^3},
\label{eq:karma_t}
\end{equation}

where \(N_{v}\) is the number of reached object-center voxels. The rotational metric (KaRMA-R), denoted by \(K_{R}\), is computed as the mean fraction of reachable orientation bins (out of 228) over up to five voxels with the highest orientation coverage. Both metrics are averaged over up to three best initial grasp configurations. The detailed evaluation procedure is provided in~\cite{ref24}.

Following the original KaRMA formulation, the reference length \(L_{\mathrm{ref},r,0}\) is defined as the sum of the maximum distance between finger base joints and the median finger chain length of the original robotic model. This reference length was retained for all species-derived models within each robotic template. To evaluate the effect of object size, the object radius \(r_{o}\) was varied using a dimensionless coefficient \(\lambda_{o}\), while the voxel edge length \(\Delta_{K}\) was held constant:

\begin{equation}
r_o=\lambda_o L_{\mathrm{ref},r,0},\qquad
\Delta_K=0.05L_{\mathrm{ref},r,0}.
\label{eq:object_size}
\end{equation}

The coefficient \(\lambda_{o}\) was varied from 0.05 to 0.95 at intervals of 0.10, yielding ten object sizes per model and 420 evaluation conditions in total. The capsule radius was defined as

\begin{equation}
    r_c =
    \begin{cases}
        0.059L_{\mathrm{ref},r,0}, &
        r \in \{\mathrm{Shadow},\mathrm{Allegro}\},\\
        0.050L_{\mathrm{ref},r,0}, &
        r = \mathrm{LEAP}.
    \end{cases}
\label{eq:capsule_radius}
\end{equation}

For Shadow and Allegro, the capsule radius followed the original KaRMA configuration. For LEAP, applying the length proportions of \emph{Pongo pygmaeus} resulted in a thumb distal segment shorter than the capsule radius defined by the original coefficient. Therefore, the coefficient was reduced from 0.059 to 0.050 and consistently applied to all LEAP-based models, including the original model.

The original KaRMA evaluation algorithm was retained, with the configuration loader modified to allow a fixed reference length. The capsule radius, voxel edge length, and other numerical parameters were held constant within each robotic template while varying the object radius. Evaluations without numerical scores were classified as unavailable (N/A). Returned scores associated with non-feasible selected seeds were identified separately and were not interpreted as valid manipulation outcomes.

\section{Analysis}\label{sec:analysis}

\subsection{Geometric opposition potential}\label{subsec:opposition}

Let \(S_{T}\) and \(S_{I}\) denote the detected thumb and index voxel sets. The common set is \(S_{O} = S_{T} \cap S_{I}\). Membership in this set means that both fingers reach the same voxel, potentially at different positions within that voxel; it does not require exact fingertip coincidence. With the common fingertip grid, the detected individual and common workspace volumes are

\begin{equation}
V_T=|S_T|\Delta^3,\quad
V_I=|S_I|\Delta^3,\quad
V_O=|S_O|\Delta^3.
\label{eq:volume}
\end{equation}

The volumes are reported in \(\mathrm{cm}^{3}\); for \(\Delta = 5\,\mathrm{mm}\), each occupied voxel contributes \(0.125\ \mathrm{cm}^{3}\). To distinguish the absolute common volume from the fraction of each individual workspace shared with the other finger, two utilization ratios are defined:

\begin{equation}
C_T=\frac{V_O}{V_T},\qquad
C_I=\frac{V_O}{V_I}.
\label{eq:utilization}
\end{equation}

The relative overlap of the two sets is also evaluated using the Jaccard index,

\begin{equation}
C_J=\frac{|S_T\cap S_I|}{|S_T\cup S_I|}
=\frac{V_O}{V_T+V_I-V_O}.
\label{eq:jaccard}
\end{equation}

All individual volumes are positive in the present dataset. The utilization ratios and the Jaccard index are thus well-defined and bounded between zero and one. They describe the relative sizes of the detected sets. An increased ratio can result from a decrease in its denominator without an increase in the common volume.

\subsection{Comparison and association analysis}\label{subsec:comparison}

For each robotic template, the 13 species-derived models are compared with the original geometry. The seven-length sum and the KaRMA parameters other than the object radius are held fixed within that template. The absolute metrics are reported together with selected relative changes defined by

\begin{equation}
\delta_{r,s}(X)=100\frac{X_{r,s}-X_{r,0}}{X_{r,0}}\,[\%],
\label{eq:change}
\end{equation}

for a nonzero baseline metric \(X_{r,0}\). Relative changes in KaRMA scores are evaluated at the same object radius, provided that both models return scores with feasible selected seeds. Comparisons across templates are descriptive because the reference lengths, joint architectures, mechanical offsets, and capsule-radius coefficients differ.

To examine the relationship between geometric opposition potential and manipulation, Pearson correlation coefficients are calculated for each robotic template using its species-derived models, without including the original reference model. For paired observations \((x_{s},y_{s})\),

\begin{equation}
\rho_{xy}=
\frac{\sum_s(x_s-\bar{x})(y_s-\bar{y})}
{\sqrt{\sum_s(x_s-\bar{x})^2\sum_s(y_s-\bar{y})^2}}.
\label{eq:pearson}
\end{equation}

Spearman rank correlations are additionally evaluated for the relationships between common workspace volume and the manipulation scores at the reference radius (\(\lambda_{o} = 0.05\)), using average ranks for tied observations. At this radius, unavailable scores are excluded, while returned scores associated with non-feasible selected seeds are identified separately and excluded in a sensitivity analysis. For the comparison across object sizes, only scores with feasible selected seeds are used. Correlations are calculated separately for each template and radius, and are not reported for fewer than three paired observations or constant variables. An additional comparison using the same species-derived models across radii is performed to examine the influence of changes in sample composition. No population-level inferences are drawn from the 13 species-level vectors.

A complementary geometric variable is the base separation fraction

\begin{equation}
\lambda_d=\frac{d}{L_{r,0}}.
\label{eq:lambda}
\end{equation}

The length constraint in Eq.~\eqref{eq:normalization} implies

\begin{equation}
\frac{\sum_{i=1}^3(l_{T,i}+l_{I,i})}{L_{r,0}}
=1-\lambda_d.
\label{eq:allocation}
\end{equation}

This identity describes a coupled redistribution of the selected lengths: an increase in the base separation fraction necessarily decreases the sum allocated to the six selected finger segments. The correlation between \(\lambda_{d}\) and \(V_{O}\) is evaluated to describe this association, without interpreting it as an isolated causal effect of base separation. The relative orientation of the chains, individual segment proportions, and joint limits determine the actual shape of the workspaces and are not independent variables in this comparison.

\section{Results}\label{sec:results}

\subsection{Model and evaluation status}\label{subsec:status}

All 42 generated kinematic models passed the model checks. For every model, the intersection \(S_{T} \cap S_{I}\) from the individual scans was identical to the stored common-workspace voxel set from the initial direct overlap scan; there were no additional or missing voxel indices. This establishes agreement between the two numerical scans at the specified discretization and inverse kinematics (IK) settings. It does not establish convergence with respect to voxel size or completeness of the bounded IK search.

\begin{table}[h]
\centering
\caption{Workspace evaluation completion and KaRMA evaluation status at \(\lambda_{o} = 0.05\), classified by selected-seed feasibility and score availability.}
\label{tab:status}
\small
\setlength{\tabcolsep}{3pt}
\begin{tabular}{lrrrr}
\toprule
 & Workspace & \multicolumn{3}{c}{KaRMA} \\
\cmidrule(lr){3-5}
Template & completed & Feasible & Non-feas. & N/A \\
\midrule
Shadow & 14 & 13 & 1 & 0 \\
Allegro & 14 & 9 & 1 & 4 \\
LEAP & 14 & 14 & 0 & 0 \\
\midrule
Total & 42 & 36 & 2 & 4 \\
\bottomrule
\end{tabular}
\end{table}

\begin{figure*}[!t]
\centering
\includegraphics[width=.91\textwidth]{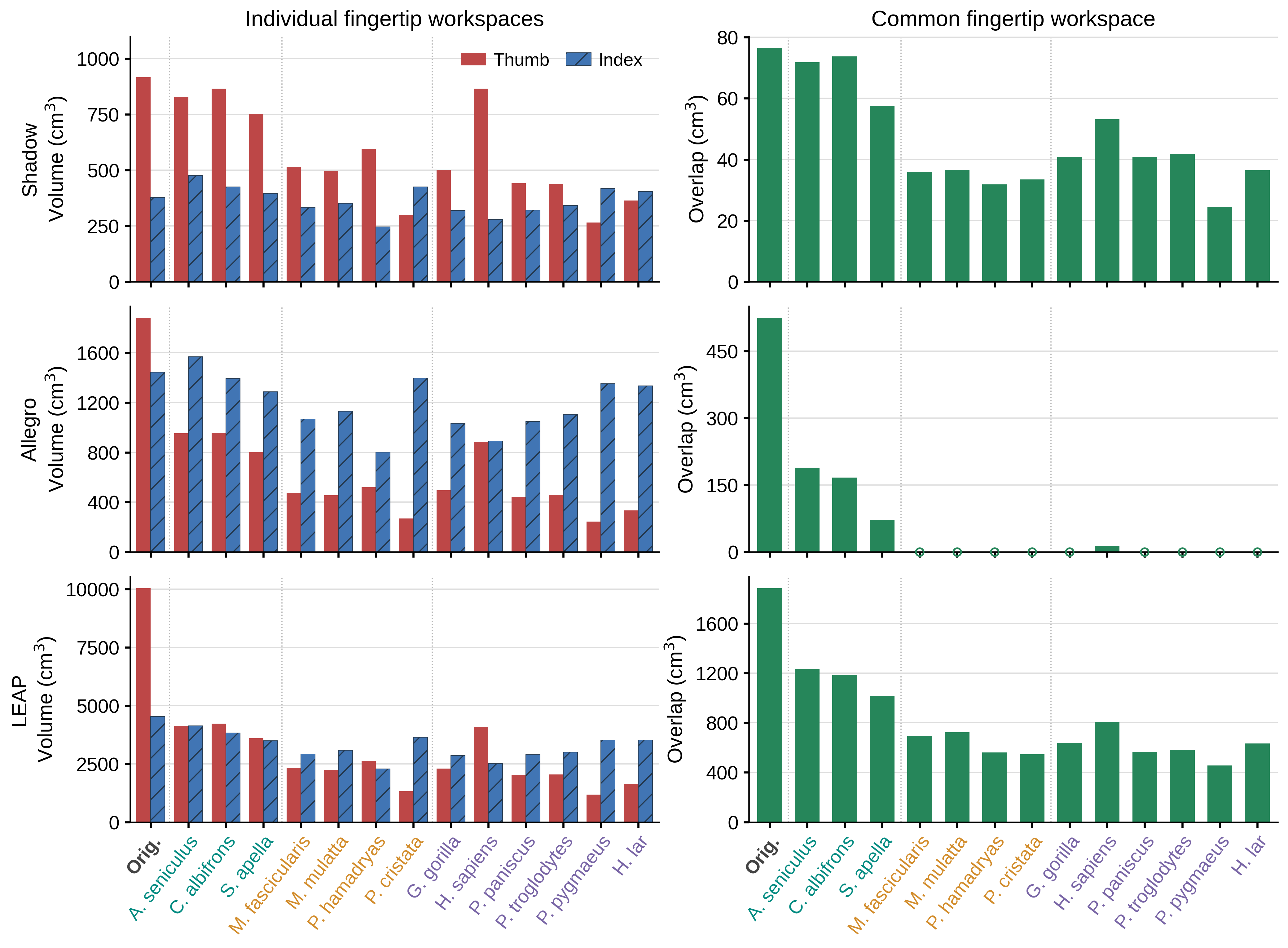}
\caption{Individual (left) and common (right) fingertip workspace volumes for all 42 models. Solid red and diagonally hatched blue bars represent the thumb and index finger workspaces, respectively. Open circles indicate zero detected common workspace volume. Vertical scales differ across templates and panels.}
\label{fig:volumes}
\end{figure*}

\begin{table*}[!t]
\centering
\caption{Kinematic evaluation results for the original robotic models. All KaRMA scores were obtained with feasible selected seeds at \(\lambda_{o} = 0.05\).}
\label{tab:original}
\small
\begin{tabular}{lrrrrrrrr}
\toprule
Template & $V_T$ (cm$^3$) & $V_I$ (cm$^3$) & $V_O$ (cm$^3$) & $C_T$ (\%) & $C_I$ (\%) & $C_J$ & $K_T$ & $K_R$ \\
\midrule
Shadow & 917.375 & 378.375 & 76.500 & 8.339 & 20.218 & 0.0627 & 0.013208 &0.1596 \\
Allegro & 1879.000 & 1443.500 & 523.875 & 27.881 & 36.292 & 0.1872 & 0.054667 & 0.3348 \\
LEAP & 10039.375 & 4530.000 & 1883.750 & 18.764 & 41.584 & 0.1485 & 0.108583 & 0.2883 \\
\bottomrule
\end{tabular}
\end{table*}

Table~\ref{tab:status} distinguishes the status of the KaRMA evaluations at the reference radius (\(\lambda_{o} = 0.05\)). Numerical scores were returned for 38 models, of which 36 had a selected seed reported as feasible. The Shadow model derived from \emph{P. pygmaeus} and the Allegro model derived from \emph{P. troglodytes} each returned one reached translation voxel despite a selected seed reported as non-feasible. These scores are retained as reference-radius outputs and marked separately. Four further Allegro evaluations terminated without numerical scores. The evaluation status across the ten object radii is presented in Section~\ref{subsec:karma_results}.

\subsection{Fingertip reachable workspace}\label{subsec:workspace_results}

Fig.~\ref{fig:volumes} presents the individual workspace volumes and their intersections. Table~\ref{tab:original} gives the evaluation metrics for the three original models. The original LEAP model has the largest absolute common workspace (\(1883.750\ \mathrm{cm}^{3}\)), whereas the original Allegro model has the highest Jaccard index (0.1872). Thus, even among the three original geometries, rankings by absolute and relative overlap differ.

For Shadow, the common workspace of the original model is \(76.500\ \mathrm{cm}^{3}\). The species-derived values range from \(24.500\ \mathrm{cm}^{3}\) (\emph{P. pygmaeus}) to \(73.750\ \mathrm{cm}^{3}\) (\emph{C. albifrons}). All 13 derived geometries have a smaller detected common workspace than the original. The individual thumb workspace varies from \(265.500\ \mathrm{cm}^{3}\) to \(866.250\ \ \mathrm{cm}^{3}\), while the individual index workspace varies from \(246.500\ \mathrm{cm}^{3}\) to \(476.500\ \ \mathrm{cm}^{3}\).

For Allegro, the original common volume is \(523.875\ \mathrm{cm}^{3}\). Among the derived geometries, nonzero overlap is detected for only four species: \emph{A. seniculus}, \emph{C. albifrons}, \emph{S. apella}, and \emph{H. sapiens}, with \(188.500\ \mathrm{cm}^{3}\), \(166.250\ \mathrm{cm}^{3}\), \(71.375\ \mathrm{cm}^{3}\), and \(14.000\ \mathrm{cm}^{3}\), respectively. The remaining nine species-derived models have no detected common voxels, despite having nonzero individual workspaces. In particular, the \emph{P. pygmaeus}-derived geometry retains an index workspace of \(1352.125\ \mathrm{cm}^{3}\) (93.67\% of the original index volume), while its thumb workspace is \(243.875\ \mathrm{cm}^{3}\) (12.98\% of the original thumb volume).

For LEAP, all 13 derived geometries retain nonzero common workspaces, ranging from \(455.250\ \mathrm{cm}^{3}\) to \(1232.625\ \mathrm{cm}^{3}\). These are all below the original value of \(1883.750\ \mathrm{cm}^{3}\). The three Platyrrhini-derived models have the three largest common volumes among the 13 derived models for each of the three templates.

\subsection{Relative workspace overlap}\label{subsec:overlap_results}

\begin{figure}[!t]
\centering
\includegraphics[width=.90\columnwidth]{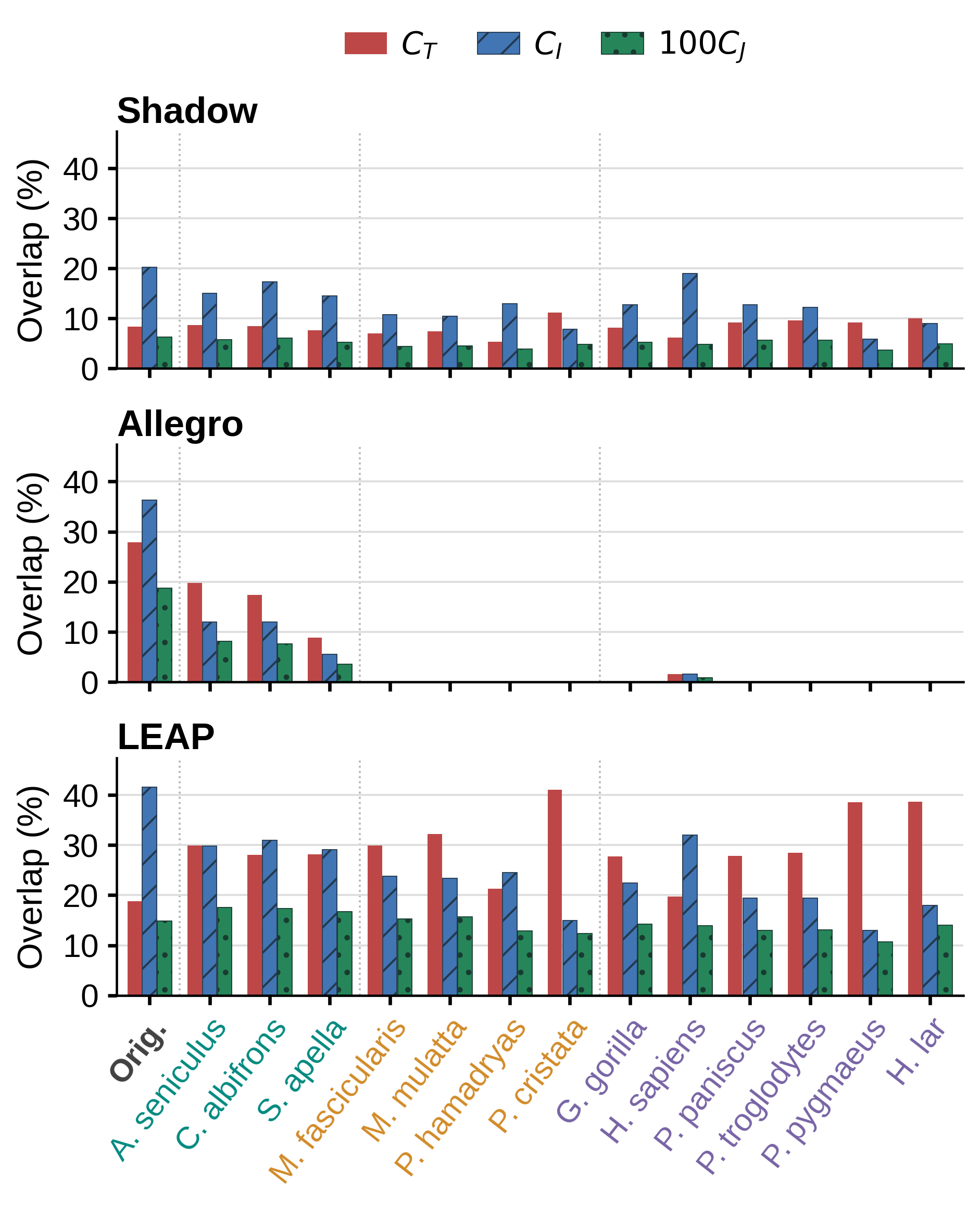}
\caption{Thumb and index workspace utilization ratios (\(C_{T}\) and \(C_{I}\)) and the Jaccard index (\(100C_{J}\)) for the original and primate-derived models, expressed as percentages. Solid red, diagonally hatched blue, and dotted green bars represent \(C_{T}\), \(C_{I}\), and 100\(C_{J}\), respectively.}
\label{fig:overlap}
\end{figure}

Fig.~\ref{fig:overlap} presents the utilization ratios and Jaccard index. For the Shadow model derived from \emph{C. albifrons}, the common volume decreases from \(76.500\ \mathrm{cm}^{3}\) to \(73.750\ \mathrm{cm}^{3}\) compared with the original model. Thumb utilization increases slightly from 8.339\% to 8.514\%, whereas index utilization decreases from 20.218\% to 17.358\%; the Jaccard index decreases from 0.0627 to 0.0606. The differences between these ratios follow from the different changes in the individual volumes.

The same distinction is more pronounced for LEAP. For example, the \emph{P. cristata}-derived model has thumb utilization of 41.030\% compared with 18.764\% for the original model, although its absolute common volume decreases from 1883.750 cm$^3$ to 544.875 cm$^3$. Its thumb workspace decreases from 10039.375 cm$^3$ to 1328.000 cm$^3$. The increase in utilization is therefore explained by the proportionally larger reduction of the denominator in Eq.~\eqref{eq:utilization}. In the \emph{A. seniculus}-derived LEAP model, the Jaccard index is 0.1754, greater than the original value of 0.1485, despite a smaller absolute common volume. An increase in relative overlap does not imply an increase in the absolute common volume.

\subsection{KaRMA translation and rotation scores}\label{subsec:karma_results}

Among the 42 models evaluated at each normalized object radius, 36, 41, 41, and 19 returned scores with feasible selected seeds at \(\lambda_{o} = 0.05,\ 0.15,\ 0.25,\) and \(0.35\), respectively. For the 252 evaluation conditions from \(\lambda_{o} = 0.45\) to \(0.95\), no feasible initial grasp candidates were detected. Although the algorithm returned a single reached voxel in these conditions, the selected seeds were non-feasible. Consequently, the detailed score comparisons are restricted to the four radii from 0.05 to 0.35. These observations describe the detection range of the numerical procedure and do not establish a theoretical limit on graspable object size.

\begin{figure*}[!t]
\centering
\includegraphics[width=.62\textwidth]{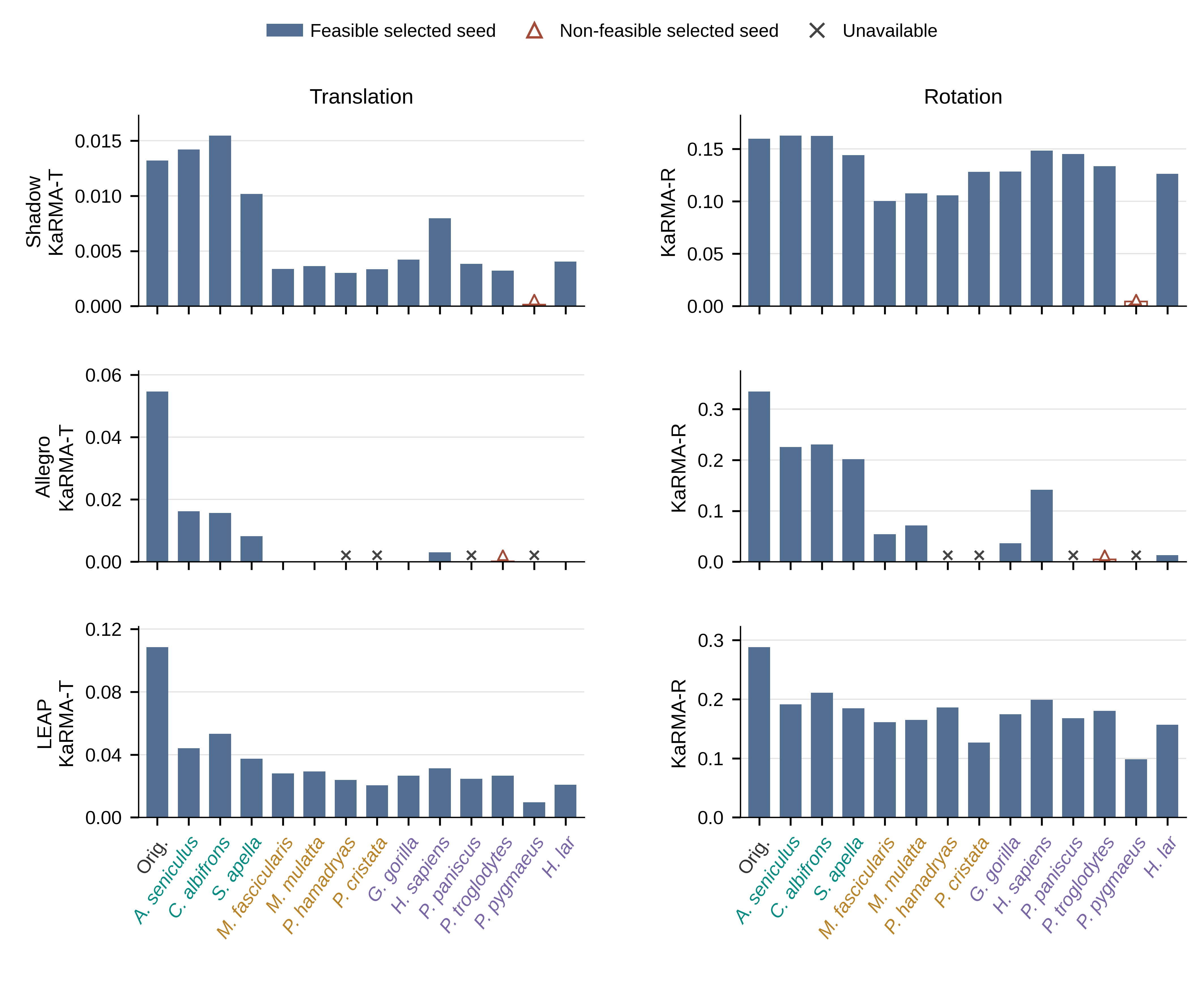}
\caption{Translational (KaRMA-T) and rotational (KaRMA-R) manipulation scores for the original and primate-derived models at \(\lambda_{o} = 0.05\). Hatched bars indicate scores returned with non-feasible selected seeds; triangles and crosses near the baseline identify non-feasible selected seeds and unavailable scores, respectively. Vertical scales differ across templates and panels.}
\label{fig:karma_reference}
\end{figure*}

\begin{figure*}[!t]
\centering
\includegraphics[width=.62\textwidth]{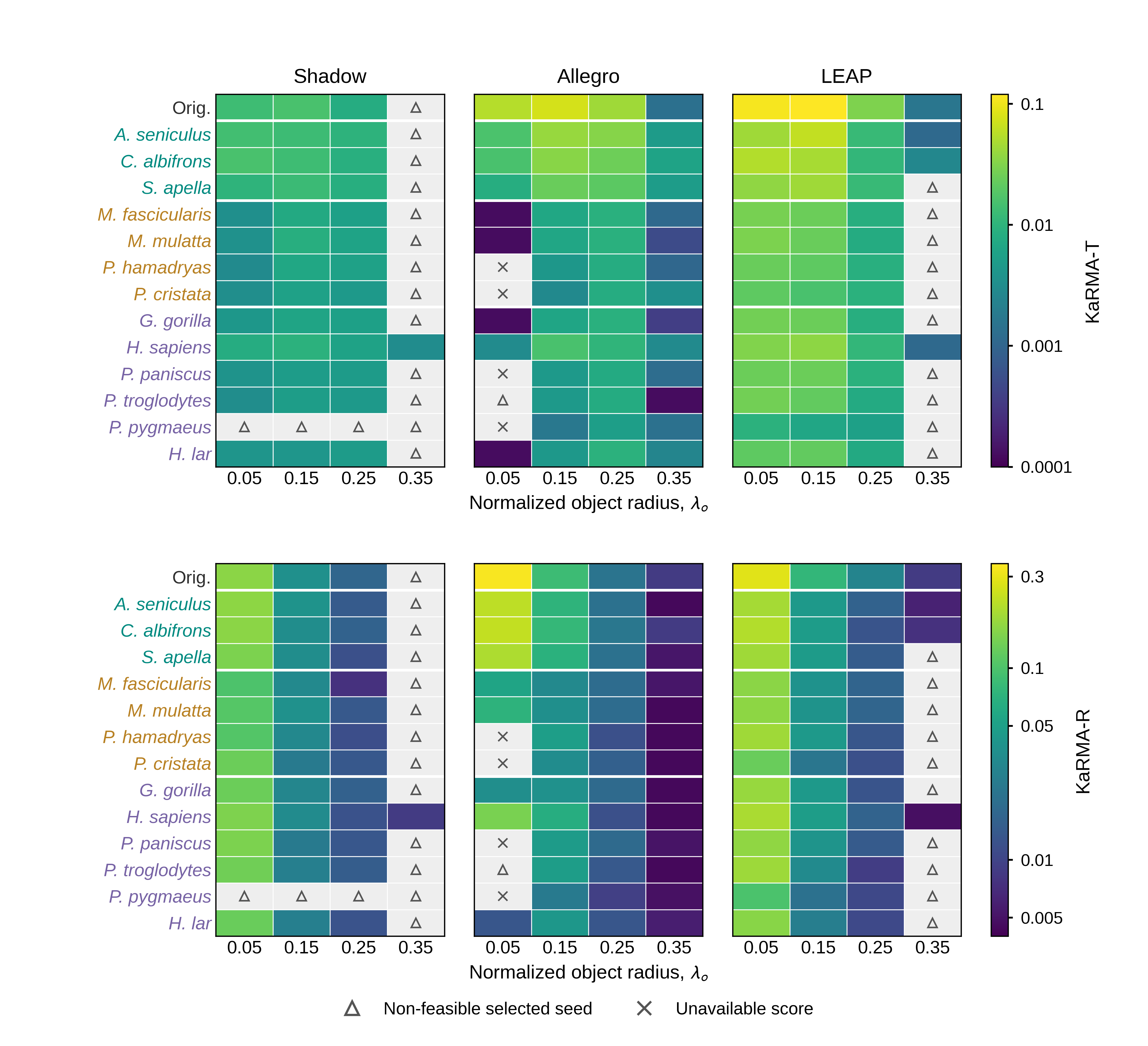}
\caption{Variation in translational (top) and rotational (bottom) manipulation scores with normalized object radius for the original and primate-derived models. Colors represent scores obtained with feasible selected seeds on a logarithmic scale. Triangles indicate non-feasible selected seeds, and crosses indicate unavailable scores. The displayed range is restricted to radii at which at least one model returns scores with a feasible selected seed.}
\label{fig:karma_object_sizes}
\end{figure*}

Figure~\ref{fig:karma_reference} shows the translation and rotation scores at the reference radius (\(\lambda_{o} = 0.05\)). The three Platyrrhini-derived models exhibit the three highest returned translation scores among the species-derived models of each template, whereas the rotation rankings differ. The \emph{A. seniculus}- and \emph{C. albifrons}-derived Shadow models exceed the original model in both metrics. In particular, the \emph{C. albifrons}-derived model achieves \(K_{T} = 0.015458\), an increase of 17.03\% despite a 3.59\% reduction in common fingertip workspace volume. Its rotation score also increases by 1.65\%. None of the species-derived Allegro or LEAP models exceeds its original model in either metric at this radius.

At \(\lambda_{o} = 0.05\), the four unavailable scores correspond to the \emph{P. hamadryas}, \emph{P. cristata}, \emph{P. paniscus}, and \emph{P. pygmaeus}-derived Allegro models. Their initial searches did not identify grasp candidates satisfying the segment-distance filter, and the subsequent fallback configurations caused numerical termination due to inconsistent joint increment bounds. All four models have zero detected common workspace volume. Among the other five Allegro models with zero detected overlap, four return scores with feasible selected seeds and one with a non-feasible selected seed. Each has a best-seed translation workspace of one voxel, illustrating the distinction between common fingertip reachability and object contact feasibility without establishing a nonzero translational travel range.

Figure~\ref{fig:karma_object_sizes} shows the variation in manipulation scores with object radius. All three original models attain their highest translation scores at \(\lambda_{o} = 0.15\) among the evaluated radii, whereas their highest rotation scores occur at \(\lambda_{o} = 0.05\). At \(\lambda_{o} = 0.15\) and \(0.25\), feasible selected seeds are obtained for all Allegro and LEAP models and 13 Shadow models. At \(\lambda_{o} = 0.35\), however, they are obtained for all 14 Allegro models, four LEAP models, and only the \emph{H. sapiens}-derived Shadow model.

The relative performance of the length proportions also varies with object size. For Shadow, the highest translation score changes from the \emph{C. albifrons}-derived model at \(\lambda_{o} = 0.05\) to the original model at \(\lambda_{o} = 0.15\) and the \emph{A. seniculus}-derived model at \(\lambda_{o} = 0.25\). At \(\lambda_{o} = 0.35\), the \emph{C. albifrons}-derived models attain the highest translation scores for Allegro (0.006125) and LEAP (0.002667), exceeding the respective original scores of 0.001375 and 0.001625. In contrast, the original Allegro and LEAP models attain the highest rotation scores at this radius, with ties where applicable. Thus, the length proportions associated with favorable translation scores need not be those associated with favorable rotation scores or remain the same across object sizes.

\subsection{Spatial comparison of representative models}\label{subsec:spatial_results}

\begin{figure}[!t]
\centering
\includegraphics[width=.83\columnwidth]{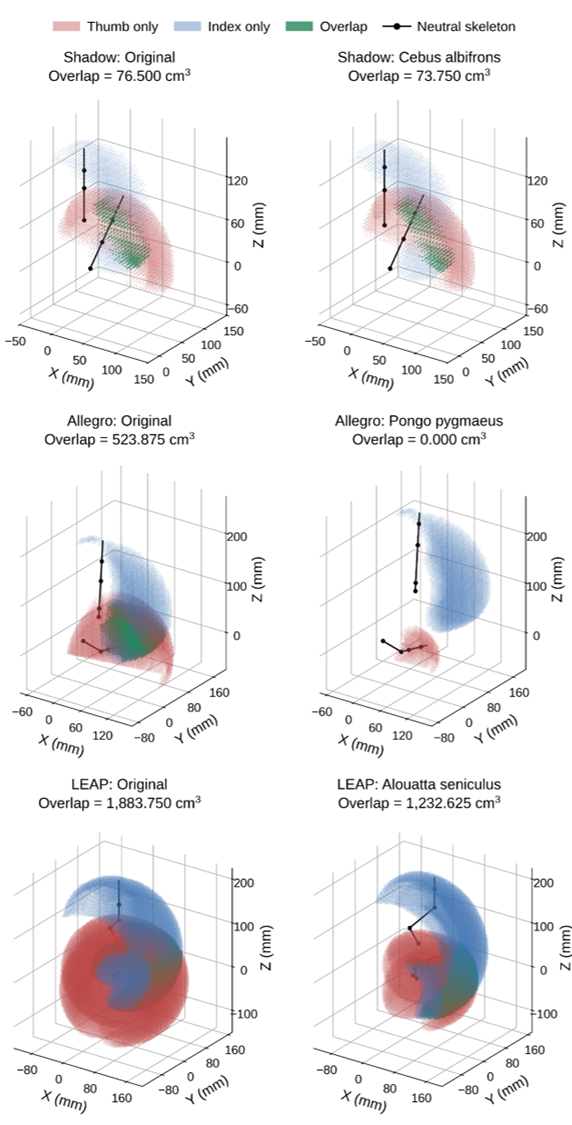}
\caption{Spatial distributions of detected fingertip workspaces for the original (left) and selected primate-derived (right) models. Each point represents the center of an occupied 5 \(mm\) voxel.}
\label{fig:workspace_examples}
\end{figure}

\begin{figure}[!t]
\centering
\includegraphics[width=.83\columnwidth]{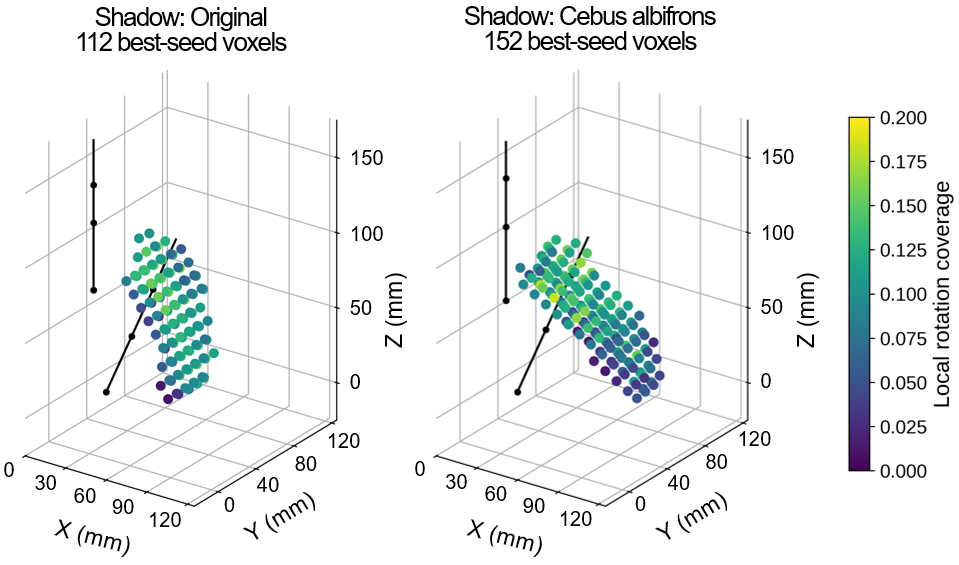}
\caption{Spatial distributions of reachable object-center voxels colored by local orientation coverage for the original and \emph{C. albifrons}-derived Shadow models at \(\lambda_{o} = 0.05\). Both distributions were obtained from the respective best initial grasps.}
\label{fig:karma_spatial}
\end{figure}

Figure~\ref{fig:workspace_examples} compares representative geometries with the corresponding original models. These examples are selected to illustrate three observed cases: a modest decrease in Shadow overlap accompanied by an increase in \(K_{T}\) at \(\lambda_{o} = 0.05\) (\emph{C. albifrons}); an Allegro model with nonzero individual volumes but no detected common voxel (\emph{P. pygmaeus}); and a LEAP model with a lower absolute common volume but a higher Jaccard index (\emph{A. seniculus}). The common workspace represents the spatial intersection of two position sets and is sensitive to both their size and relative placement. For Allegro, the separation of the detected thumb and index voxel sets in the \emph{P. pygmaeus}-derived model can be observed directly in Fig.~\ref{fig:workspace_examples}. Its base separation increases from \(53.765\,\mathrm{mm}\) to \(111.121\,\mathrm{mm}\) relative to the original, while the sum of the six adjustable finger lengths decreases by the same amount.

Figure~\ref{fig:karma_spatial} compares the spatial distributions of reachable object-center voxels and their associated orientation coverage for the original and \emph{C. albifrons}-derived Shadow models at \(\lambda_{o} = 0.05\). The number of reached object-center voxels for the best initial grasp increases from 112 to 152, despite the reduction in common fingertip workspace volume. These observations illustrate that a reduction in common fingertip workspace does not necessarily result in a reduction in the reachable object workspace under rolling contact. Note that the spatial maps represent only the results obtained from the best initial grasp, whereas the reported KaRMA scores incorporate multiple initial grasps.

\begin{figure*}[!t]
\centering
\includegraphics[width=.78\textwidth]{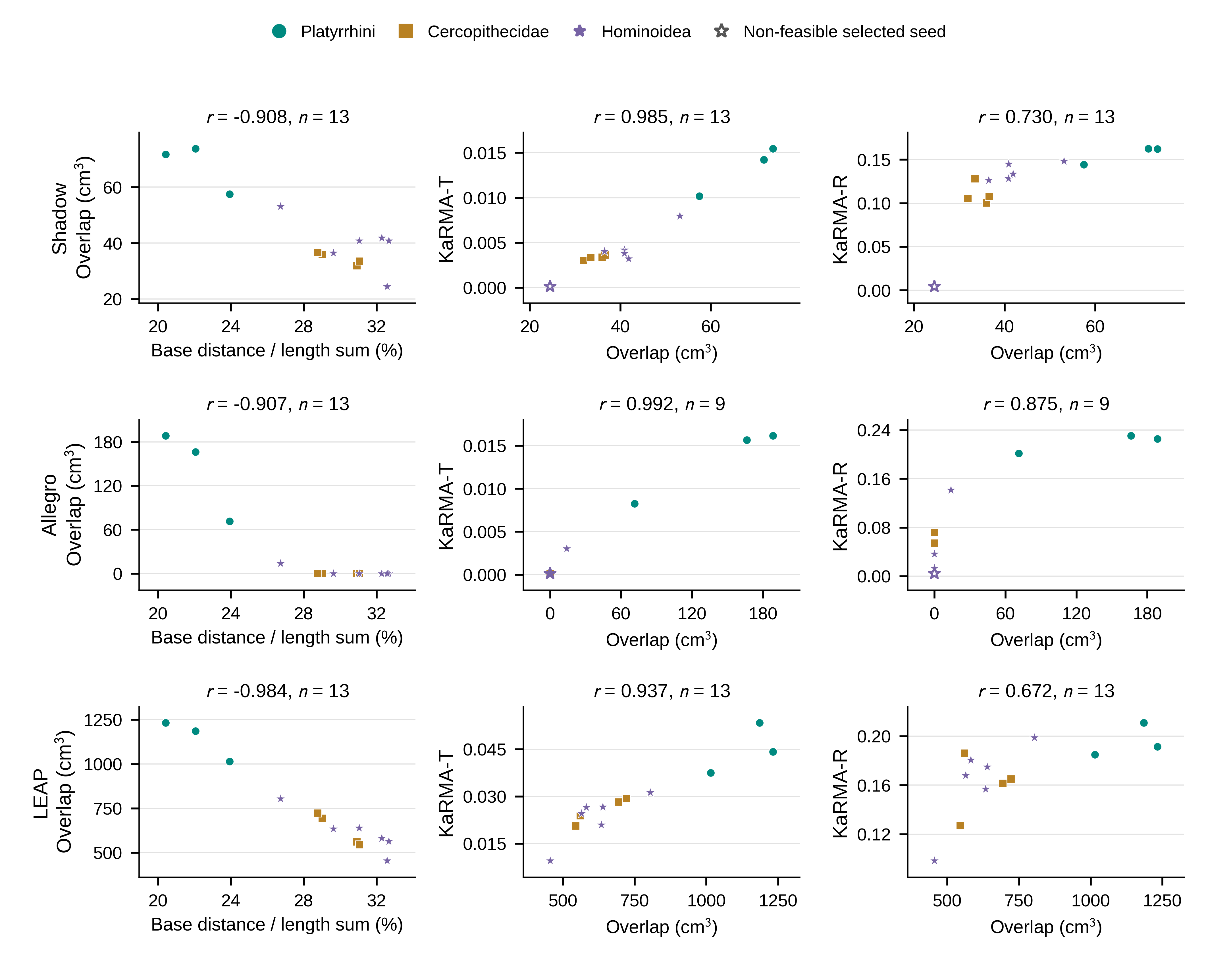}
\caption{Relationships between the base separation fraction and common workspace volume (left), and between common workspace volume and KaRMA-T (center) and KaRMA-R (right) at \(\lambda_{o} = 0.05\). Circles, squares, and stars represent Platyrrhini, Cercopithecidae, and Hominoidea, respectively. Open stars indicate scores returned with non-feasible selected seeds. Pearson correlations were calculated separately for each robotic template, excluding original models and unavailable scores.}
\label{fig:associations}
\end{figure*}

\begin{table*}[!t]
\centering
\caption{Pearson correlation coefficients between workspace metrics and KaRMA scores for primate-derived models at \(\lambda_{o} = 0.05\). Unavailable scores are excluded, while scores with non-feasible selected seeds are retained.}
\label{tab:correlations}
\small
\begin{tabular}{lrrrrrr}
\toprule
& \multicolumn{2}{c}{Shadow ($n=13$)} & \multicolumn{2}{c}{Allegro ($n=9$)} & \multicolumn{2}{c}{LEAP ($n=13$)} \\
\cmidrule(lr){2-3}\cmidrule(lr){4-5}\cmidrule(lr){6-7}
Metric & $K_T$ & $K_R$ & $K_T$ & $K_R$ & $K_T$ & $K_R$ \\
\midrule
$V_O$ & 0.985 & 0.730 & 0.992 & 0.875 & 0.937 & 0.672 \\
$C_T$ & $-0.106$ & $-0.010$ & 0.995 & 0.891 & $-0.421$ & $-0.784$ \\
$C_I$ & 0.751 & 0.734 & 0.998 & 0.901 & 0.851 & 0.880 \\
$C_J$ & 0.689 & 0.823 & 0.997 & 0.892 & 0.903 & 0.691 \\
\bottomrule
\end{tabular}
\end{table*}

\begin{table*}[!t]
\centering
\caption{Sensitivity analysis of the correlations between \(V_{O}\) and the KaRMA scores. \textbf{Returned} includes all available scores at \(\lambda_{o} = 0.05\), whereas \textbf{Feasible seed} includes only scores with feasible selected seeds. Original models are excluded.}
\label{tab:sensitivity}
\small
\begin{tabular}{llrrrrr}
\toprule
Template & Included cases & $n$ & Pearson $K_T$ & Pearson $K_R$ & Spearman $K_T$ & Spearman $K_R$ \\
\midrule
\multirow{2}{*}{Shadow} & Returned & 13 & 0.985 & 0.730 & 0.864 & 0.911 \\
& Feasible seed & 12 & 0.983 & 0.855 & 0.827 & 0.886 \\
\multirow{2}{*}{Allegro} & Returned & 9 & 0.992 & 0.875 & 1.000 & 0.895 \\
& Feasible seed & 8 & 0.992 & 0.880 & 1.000 & 0.913 \\
\multirow{2}{*}{LEAP} & Returned & 13 & 0.937 & 0.672 & 0.962 & 0.681 \\
& Feasible seed & 13 & 0.937 & 0.672 & 0.962 & 0.681 \\
\bottomrule
\end{tabular}
\end{table*}

\begin{figure*}[!t]
\centering
\includegraphics[width=.78\textwidth]{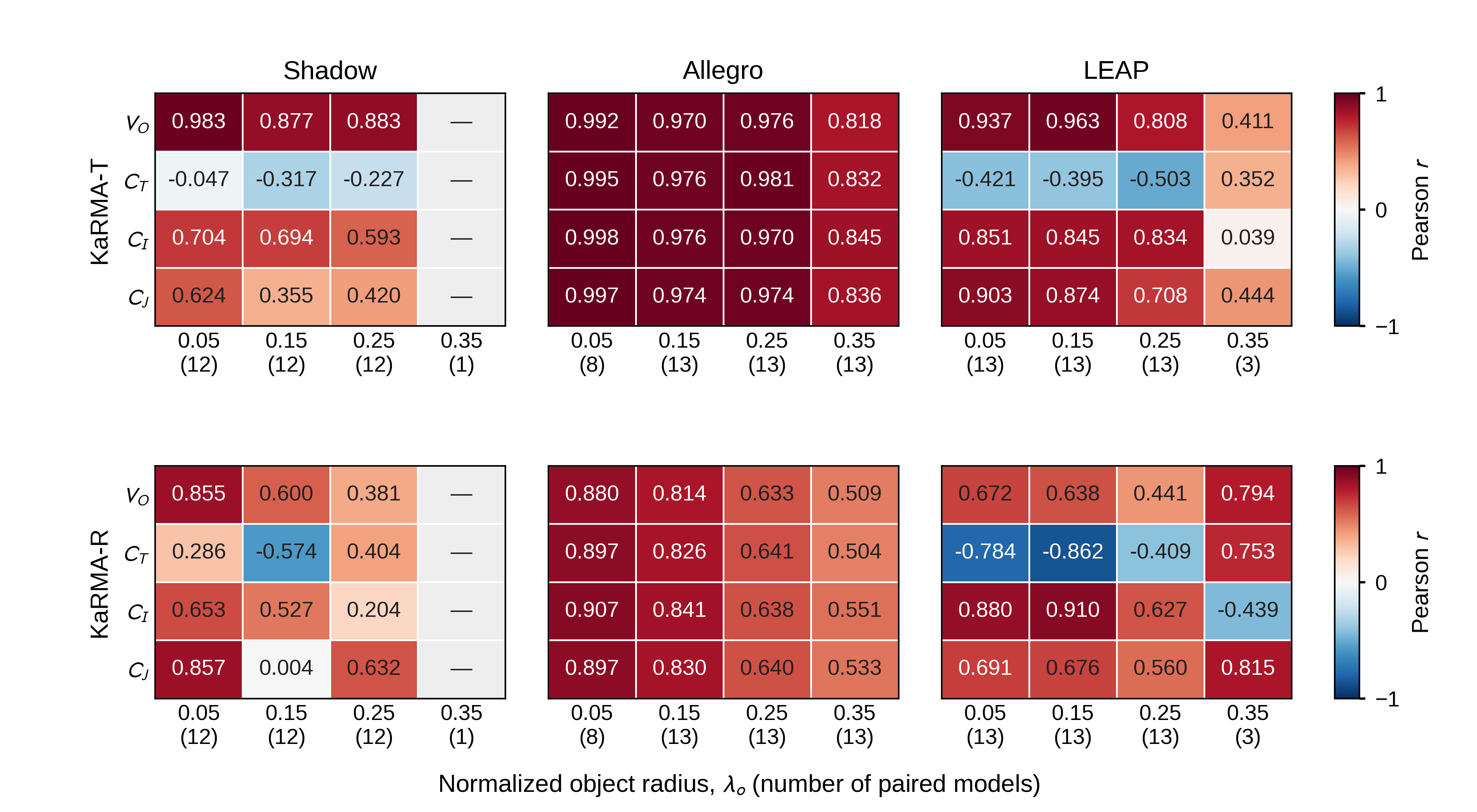}
\caption{Pearson correlation coefficients between geometric workspace metrics and KaRMA-T (top) and KaRMA-R (bottom) across normalized object radii. Only primate-derived models with available scores and feasible selected seeds are included. Numbers in parentheses indicate the number of paired observations; dashes indicate insufficient observations or undefined correlations. The LEAP coefficients at \(\lambda_{o} = 0.35\) are descriptive because only three paired observations are available.}
\label{fig:radius_correlations}
\end{figure*}

\subsection{Association between opposition potential and manipulation}\label{subsec:correlation_results}

Figure~\ref{fig:associations} shows the association between base separation fraction and common workspace volume. It also shows the associations between common workspace volume and the two KaRMA scores at the reference radius of \(\lambda_{o} = 0.05\). The correlation analysis uses the 13 primate-derived geometries per template for the geometric relationship, and 13, 9, and 13 paired observations with available KaRMA scores for Shadow, Allegro, and LEAP, respectively.

The base separation fraction exhibits negative Pearson correlations with common volume for Shadow (-0.908), Allegro (-0.907), and LEAP (-0.984). In the present design, the three Platyrrhini input vectors have smaller base separation fractions than the other ten vectors (Fig.~\ref{fig:lengths}). Under the fixed total-length constraint in Eq.~\eqref{eq:allocation}, a smaller base separation corresponds to a larger sum of finger segment lengths.

Table~\ref{tab:correlations} lists the within-template Pearson coefficients for absolute common volume and relative overlap measures at the reference radius. Common workspace volume exhibits positive correlations with \(K_{T}\) (0.937--0.992) and \(K_{R}\) (0.672--0.875) when all returned scores are considered. The relative overlap measures exhibit different associations across templates. In particular, \(C_{T}\) has negative coefficients with both manipulation scores for LEAP, whereas \(C_{I}\) has positive coefficients. Because these ratios share the common-volume numerator but depend on different denominators, their correlations cannot be interpreted as independent effects.

Table~\ref{tab:sensitivity} examines the sensitivity to selected-seed feasibility and the correlation measure. Excluding scores associated with non-feasible selected seeds leaves 12, 8, and 13 paired observations for Shadow, Allegro, and LEAP, respectively. The positive Pearson association between common workspace volume and \(K_{T}\) is maintained for all templates. However, for Shadow, the Spearman correlation with \(K_{R}\) exceeds that with \(K_{T}\) regardless of whether non-feasible selected seeds are included. Hence the stronger Pearson association with translation at this radius should not be generalized to all measures of association. The high correlations for Allegro should also be interpreted in light of the small number of paired observations and tied zero-overlap values.

Figure~\ref{fig:radius_correlations} extends the Pearson correlation analysis across object radii using only scores with feasible selected seeds. Between \(\lambda_{o} = 0.05\) and \(0.25\), the correlation between \(V_{O}\) and \(K_{T}\) remains positive and relatively high for all three templates (0.808--0.992). Over the same range, the correlation with \(K_{R}\) decreases from 0.855 to 0.381 for Shadow, from 0.880 to 0.633 for Allegro, and from 0.672 to 0.441 for LEAP. At \(\lambda_{o} = 0.35\), the coefficients for Allegro remain positive (0.818 and 0.509 for \(K_{T}\) and \(K_{R}\), respectively), whereas Shadow has too few paired observations for correlation analysis and LEAP has only three.

To examine the influence of the changing sample composition, correlations were recalculated using models with feasible selected seeds at every radius within the comparison range. The Shadow and LEAP sample memberships remain unchanged from \(\lambda_{o} = 0.05\) to \(0.25\). For Allegro, restricting the comparison to the eight common species-derived models from \(\lambda_{o} = 0.05\) to \(0.35\) yields Pearson coefficients of 0.992, 0.977, 0.981, and 0.849 for \(V_{O}\) and \(K_{T}\), and 0.880, 0.841, 0.640, and 0.448 for \(V_{O}\) and \(K_{R}\), respectively. The observed reduction in the rotational associations therefore persists when sample membership is held constant over these ranges.

\section{Discussion}\label{sec:discussion}

\textbf{Design implications} -- The relative performance of finger length proportions varies across robotic templates and object sizes. The relatively high translation scores of the Platyrrhini-derived models at the reference radius suggest that the allocation of lengths between the finger segments and the separation of the finger bases should be considered in robotic hand design. However, their individual contributions cannot be isolated under the fixed total-length constraint. Primate-derived length proportions may serve as candidate geometries, but their suitability should be evaluated for the intended joint arrangement, joint limits, and object sizes.

\textbf{Opposition and manipulation} -- Common fingertip workspace volume exhibited relatively strong positive Pearson correlations with translational manipulation scores at normalized object radii from 0.05 to 0.25. Over the same range, correlations with rotational scores were consistently lower and decreased as the object radius increased. Fingertip overlap does not account for the separation of contact points on an object or the ability to maintain contact during object motion. An increase in relative overlap does not necessarily imply an increase in absolute workspace volume.

\textbf{Limitations and future research} -- The present study considered selected species-level length proportions without incorporating species-specific joint architectures, joint limits, or morphological variability. Mapping the index metacarpal length to robotic finger base separation represents a modeling assumption rather than an anatomical correspondence. The manipulation evaluation was restricted to spherical objects, discretely sampled radii, and uncoupled kinematic models. The results characterize kinematic manipulation capability rather than physical manipulation performance. The finite grasp search and numerical discretization also limit the interpretation of undetected configurations. Future research will investigate the influence of object shape and develop kinematic evaluation methods for manipulation involving more than two fingers.

\section{Conclusion}\label{sec:conclusion}

This study evaluated the effects of primate-derived thumb and index finger length proportions on geometric opposition potential and two-finger manipulation capability using 42 kinematic models. Although all primate-derived models exhibited smaller common fingertip workspaces than their original models, some achieved higher manipulation scores at specific object sizes. The relative performance of the length proportions varied with robotic template and object size. Common workspace volume maintained relatively high positive Pearson correlations with translational manipulation scores at normalized object radii from 0.05 to 0.25, whereas its correlations with rotational manipulation scores decreased over the same range. These results suggest that finger length proportions should be evaluated for the intended joint architecture and object size rather than on the basis of fingertip workspace overlap alone. The results of this study may provide a reference for determining finger segment lengths in the kinematic design of robotic hands.

\bibliographystyle{IEEEtran}
\bibliography{bibtex}

@article{ref1,
  title={Prehension kinematics in humans and macaques},
  author={Yan, Yuke and Sobinov, Anton R and Bensmaia, Sliman J},
  journal={Journal of Neurophysiology},
  volume={127},
  number={6},
  pages={1669--1678},
  year={2022},
  publisher={American Physiological Society, Rockville, MD}
}

@article{ref2,
  title={Form, function and evolution of the human hand},
  author={Kivell, Tracy L and Baraki, Niguss and Lockwood, Victoria and Williams-Hatala, Erin Marie and Wood, Bernard A},
  journal={American Journal of Biological Anthropology},
  volume={181},
  pages={6--57},
  year={2023},
  publisher={Wiley Online Library}
}

@article{ref3,
  title={Unconstrained 3D-kinematics of prehension in five primates: lemur, capuchin, gorilla, chimpanzee, human},
  author={Reghem, Elodie and Ch{\`e}ze, Laurence and Coppens, Yves and Pouydebat, Emmanuelle},
  journal={Journal of Human Evolution},
  volume={65},
  number={3},
  pages={303--312},
  year={2013},
  publisher={Elsevier}
}

@article{ref4,
  title={Estimating thumb--index finger precision grip and manipulation potential in extant and fossil primates},
  author={Feix, Thomas and Kivell, Tracy L and Pouydebat, Emmanuelle and Dollar, Aaron M},
  journal={Journal of the Royal Society Interface},
  volume={12},
  number={106},
  pages={20150176},
  year={2015}
}

@article{ref5,
  title={The impact of hand proportions on tool grip abilities in humans, great apes and fossil hominins: A biomechanical analysis using musculoskeletal simulation},
  author={Bardo, Ameline and Vigouroux, Laurent and Kivell, Tracy L and Pouydebat, Emmanuelle},
  journal={Journal of human evolution},
  volume={125},
  pages={106--121},
  year={2018},
  publisher={Elsevier}
}

@article{ref6,
  title={Dimensional synthesis of three-fingered robot hands for maximal precision manipulation workspace},
  author={Borr{\`a}s, J{\'u}lia and Dollar, Aaron M},
  journal={The International Journal of Robotics Research},
  volume={34},
  number={14},
  pages={1731--1746},
  year={2015},
  publisher={SAGE Publications, Sage UK: London, England}
}

@article{ref7,
  title={Design and implementation of an anthropomorphic hand for replicating human grasping functions},
  author={Xiong, Cai-Hua and Chen, Wen-Rui and Sun, Bai-Yang and Liu, Ming-Jin and Yue, Shi-Gang and Chen, Wen-Bin},
  journal={IEEE Transactions on Robotics},
  volume={32},
  number={3},
  pages={652--671},
  year={2016},
  publisher={IEEE}
}

@inproceedings{ref8,
  title={Orca: An open-source, reliable, cost-effective, anthropomorphic robotic hand for uninterrupted dexterous task learning},
  author={Christoph, Clemens C and Eberlein, Maximilian and Katsimalis, Filippos and Roberti, Arturo and Sympetheros, Aristotelis and Vogt, Michel R and Liconti, Davide and Yang, Chenyu and Cangan, Barnabas Gavin and Hinchet, Ronan J and others},
  booktitle={2025 IEEE/RSJ International Conference on Intelligent Robots and Systems (IROS)},
  pages={8503--8510},
  year={2025},
  organization={IEEE}
}

@article{ref9,
  title={Leap hand: Low-cost, efficient, and anthropomorphic hand for robot learning},
  author={Shaw, Kenneth and Agarwal, Ananye and Pathak, Deepak},
  journal={arXiv preprint arXiv:2309.06440},
  year={2023}
}

@article{ref10,
  title={Learning dexterous in-hand manipulation},
  author={Andrychowicz, OpenAI: Marcin and Baker, Bowen and Chociej, Maciek and Jozefowicz, Rafal and McGrew, Bob and Pachocki, Jakub and Petron, Arthur and Plappert, Matthias and Powell, Glenn and Ray, Alex and others},
  journal={The International Journal of Robotics Research},
  volume={39},
  number={1},
  pages={3--20},
  year={2020},
  publisher={SAGE Publications, Sage UK: London, England}
}

@article{ref11,
  title={Hierarchical tactile-based control decomposition of dexterous in-hand manipulation tasks},
  author={Veiga, Filipe and Akrour, Riad and Peters, Jan},
  journal={Frontiers in Robotics and AI},
  volume={7},
  pages={521448},
  year={2020},
  publisher={Frontiers Media SA}
}

@article{ref12,
  title={Integrated linkage-driven dexterous anthropomorphic robotic hand},
  author={Kim, Uikyum and Jung, Dawoon and Jeong, Heeyoen and Park, Jongwoo and Jung, Hyun-Mok and Cheong, Joono and Choi, Hyouk Ryeol and Do, Hyunmin and Park, Chanhun},
  journal={Nature communications},
  volume={12},
  number={1},
  pages={7177},
  year={2021},
  publisher={Nature Publishing Group UK, London}
}

@article{ref13,
  title={Biomimetic rigid-soft finger design for highly dexterous and adaptive robotic hands},
  author={Zhang, Ningbin and Zhou, Peiwei and Yang, Xinyu and Shen, Fengjie and Ren, Jieji and Hou, Tengyu and Dong, Le and Bian, Rong and Wang, Dong and Gu, Guoying and others},
  journal={Science Advances},
  volume={11},
  number={17},
  pages={eadu2018},
  year={2025},
  publisher={American Association for the Advancement of Science}
}

@article{ref14,
  title={ADAPT-Teleop: robotic hand with human matched embodiment enables dexterous teleoperated manipulation},
  author={Junge, Kai and Hughes, Josie},
  journal={npj Robotics},
  volume={3},
  number={1},
  pages={31},
  year={2025},
  publisher={Nature Publishing Group UK, London}
}

@article{ref15,
  title={Embedding high-resolution touch across robotic hands enables adaptive human-like grasping},
  author={Zhao, Zihang and Li, Wanlin and Li, Yuyang and Liu, Tengyu and Li, Boren and Wang, Meng and Du, Kai and Liu, Hangxin and Zhu, Yixin and Wang, Qining and others},
  journal={Nature Machine Intelligence},
  volume={7},
  number={6},
  pages={889--900},
  year={2025},
  publisher={Nature Publishing Group UK, London}
}

@article{ref16,
  title={Critical review on the relationship between design variables and performance of dexterous hands: a quantitative analysis},
  author={Jiang, Lei and Fu, Chaojie and Liang, Yanhong and Jin, Yongbin and Wang, Hongtao},
  journal={Frontiers in Neurorobotics},
  volume={18},
  pages={1513458},
  year={2025},
  publisher={Frontiers Media SA}
}

@article{ref17,
  title={Effect of hand design and object size on the workspace of three-fingered hands},
  author={Hota, Roshan Kumar and Kumar, CS},
  journal={Mechanism and Machine Theory},
  volume={133},
  pages={311--328},
  year={2019},
  publisher={Elsevier}
}

@inproceedings{ref18,
  title={Kinematic optimization of an underactuated anthropomorphic prosthetic hand},
  author={Votta, Ann Marie and G{\"u}nay, Sezen Ya{\u{g}}mur and Zylich, Brian and Skorina, Erik and Rameshwar, Raagini and Erdo{\u{g}}mu{\c{s}}, Deniz and Onal, Cagdas D},
  booktitle={2020 IEEE/RSJ International Conference on Intelligent Robots and Systems (IROS)},
  pages={3397--3403},
  year={2020},
  organization={IEEE}
}

@article{ref19,
  title={Geometric design-based dimensional synthesis of a novel metamorphic multi-fingered hand with maximal workspace},
  author={An, Wei and Wei, Jun and Lu, Xiaoyu and Dai, Jian S and Li, Yanzeng},
  journal={Chinese Journal of Mechanical Engineering},
  volume={34},
  number={1},
  pages={41},
  year={2021},
  publisher={Springer}
}

@article{ref20,
  title={Quantitative Evaluation of Thumb Degrees of Freedom Relevance in Anthropomorphic Robot Hands},
  author={Polzin, Sebastian and Farooq, Omar and Gossen, Daniel and Riswadkar, Shubhankar and H{\"u}sing, Mathias and Corves, Burkhard and Brezing, Alexander},
  journal={Robotics},
  volume={15},
  number={5},
  pages={101},
  year={2026},
  publisher={MDPI}
}

@article{ref21,
  title={Assessing the manipulative potentials of monkeys, apes and humans from hand proportions: implications for hand evolution},
  author={Liu, Ming-Jin and Xiong, Cai-Hua and Hu, Di},
  journal={Proceedings of the Royal Society B: Biological Sciences},
  volume={283},
  number={1843},
  pages={20161923},
  year={2016}
}

@article{ref22,
  title={Exploring the existence of better hands for manipulation than the human hand based on hand proportions},
  author={Hu, Di and Xiong, Cai-Hua and Liu, Ming-Jin},
  journal={Journal of theoretical biology},
  volume={440},
  pages={100--111},
  year={2018},
  publisher={Elsevier}
}

@article{ref23,
  title={A comprehensive review of dexterous robotic hands: Design, implementation, and evaluation},
  author={Lin, Yu-Ying and Raj, Ritik and Juang, Jia-Yang},
  journal={Bioinspiration \& Biomimetics},
  volume={20},
  number={4},
  pages={041003},
  year={2025},
  publisher={IOP Publishing}
}

@inproceedings{ref24,
  title={A Kinematic Metric for Fine Manipulation Ability in Robotic Hands},
  author={Peticco, Martin and Agrawal, Pulkit},
  booktitle={2026 IEEE/RSJ International Conference on Intelligent Robots and Systems (IROS)},
  pages={1428--1435},
  year={2026},
  organization={IEEE}
}

@inproceedings{ref25,
  title={The Elliott and connolly Benchmark: a test for evaluating the in-hand dexterity of robot hands},
  author={Coulson, Ryan and Li, Chao and Majidi, Carmel and Pollard, Nancy S},
  booktitle={2020 IEEE-RAS 20th International Conference on Humanoid Robots (Humanoids)},
  pages={238--245},
  year={2021},
  organization={IEEE}
}

@article{ref26,
  title={An accessible, open-source dexterity test: evaluating the grasping and dexterous manipulation capabilities of humans and robots},
  author={Elangovan, Nathan and Chang, Che-Ming and Gao, Geng and Liarokapis, Minas},
  journal={Frontiers in Robotics and AI},
  volume={9},
  pages={808154},
  year={2022},
  publisher={Frontiers Media SA}
}

@article{ref27,
  title={A benchmark of dexterity for anthropomorphic robotic hands},
  author={Liconti, Davide and Zhou, Yuning and Toshimitsu, Yasunori and Hinchet, Ronan and Appius, Aurel X and Katzschmann, Robert K},
  journal={IEEE Robotics and Automation Letters},
  year={2026},
  publisher={IEEE}
}

@article{ref29,
  title={Dexterous manipulation with robotic hands: a contact-centric perspective from explicit contact models to learned policies},
  author={Zhu, Bi-Ke and Ding, Yuetong and Zhang, Dongyuan and Han, Haoqi and Hu, Zihan and Chen, Lekai and Wang, Hesheng},
  journal={National Science Review},
  volume={13},
  number={21},
  pages={nwag618},
  year={2026},
  publisher={Oxford University Press}
}

@article{ref31,
  title={Survey of learning-based approaches for robotic in-hand manipulation},
  author={Weinberg, Abraham Itzhak and Shirizly, Alon and Azulay, Osher and Sintov, Avishai},
  journal={Frontiers in Robotics and AI},
  volume={11},
  pages={1455431},
  year={2024},
  publisher={Frontiers Media SA}
}

@article{ref32,
  title={Kinematic optimization of phalanx length ratios in robotic hands using potential dexterity},
  author={Kang, HyoJae and Lee, Joonho and Ahn, Jeongdo and Park, Dong Il},
  journal={arXiv preprint arXiv:2604.20686},
  year={2026}
}

\end{document}